\PassOptionsToPackage{table}{xcolor}
\documentclass{bmvc2k}
\usepackage{multicol}
\usepackage{booktabs}
\usepackage{tabularx}
\usepackage{array}
\usepackage{float}
\usepackage{caption}
\usepackage{placeins}     
\usepackage{amsfonts}
\usepackage{amssymb}
\usepackage{algorithm}
\usepackage{algorithmic}
\usepackage{adjustbox}
\usepackage{makecell}
\usepackage{multirow}
\usepackage{rotating}
\usepackage{wrapfig}
\definecolor{Gray}{gray}{0.85}
\usepackage{microtype}
\title{NullGuard: Null-Space Embedding for Driftless Invisible Image Watermarking}

\addauthor{Inzamamul Alam}{inzi15@g.skku.edu}{1}
\addauthor{Md Tanvir Islam}{tanvirnwu@knu.ac.kr}{2}
\addauthor{Juhun Lee}{josejhlee@g.skku.edu}{1}
\addauthor{Sangtae Ahn}{stahn@knu.ac.kr}{2}
\addauthor{Simon S. Woo$^{*}$}{swoo@g.skku.edu}{1, 3}

\addinstitution{
\raggedright
Sungkyunkwan University,\\
Suwon, Republic of Korea
}
\addinstitution{
\raggedright
Kyungpook National University,\\
Daegu, Republic of Korea\\
}
\addinstitution{
\raggedright
Secure Machines Lab,\\
Suwon, Republic of Korea\\
\makebox[0pt][r]{\textsuperscript{*}}Corresponding author
}

\runninghead{Inzamamul, Tanvir, Juhun, Sangtae, Simon}{NullGuard}

\begin{document}

\maketitle

\vspace{-0.5cm}
\begin{abstract}
Recent progress in text-to-image diffusion has increased the need for invisible and tamper-resilient watermarking that preserves visual fidelity and prompt alignment. Existing methods often trade off robustness, imperceptibility, or scalability, and may introduce semantic drift. We introduce \emph{NullGuard}, a training-free, plug-and-play framework that embeds cryptographically keyed signals in low-sensitivity directions of pretrained diffusion Jacobians through user-specific rotations. A lightweight Gauss--Newton pivot with perceptual masking restricts perturbations to watermark-relevant components, while a calibrated keyed forward likelihood-gap test enables reliable verification. Experiments on MS-COCO and DiffusionDB show that \emph{NullGuard} achieves up to 99\% detection under common attacks, including blur and JPEG compression, while maintaining PSNR $\ge$ 45 dB and strong semantic fidelity.

\end{abstract}

\section{Introduction}
\begin{wrapfigure}{r}{0.50\textwidth}
    \centering
    \vspace{-0.30cm}
    \includegraphics[width=0.42\textwidth,keepaspectratio]{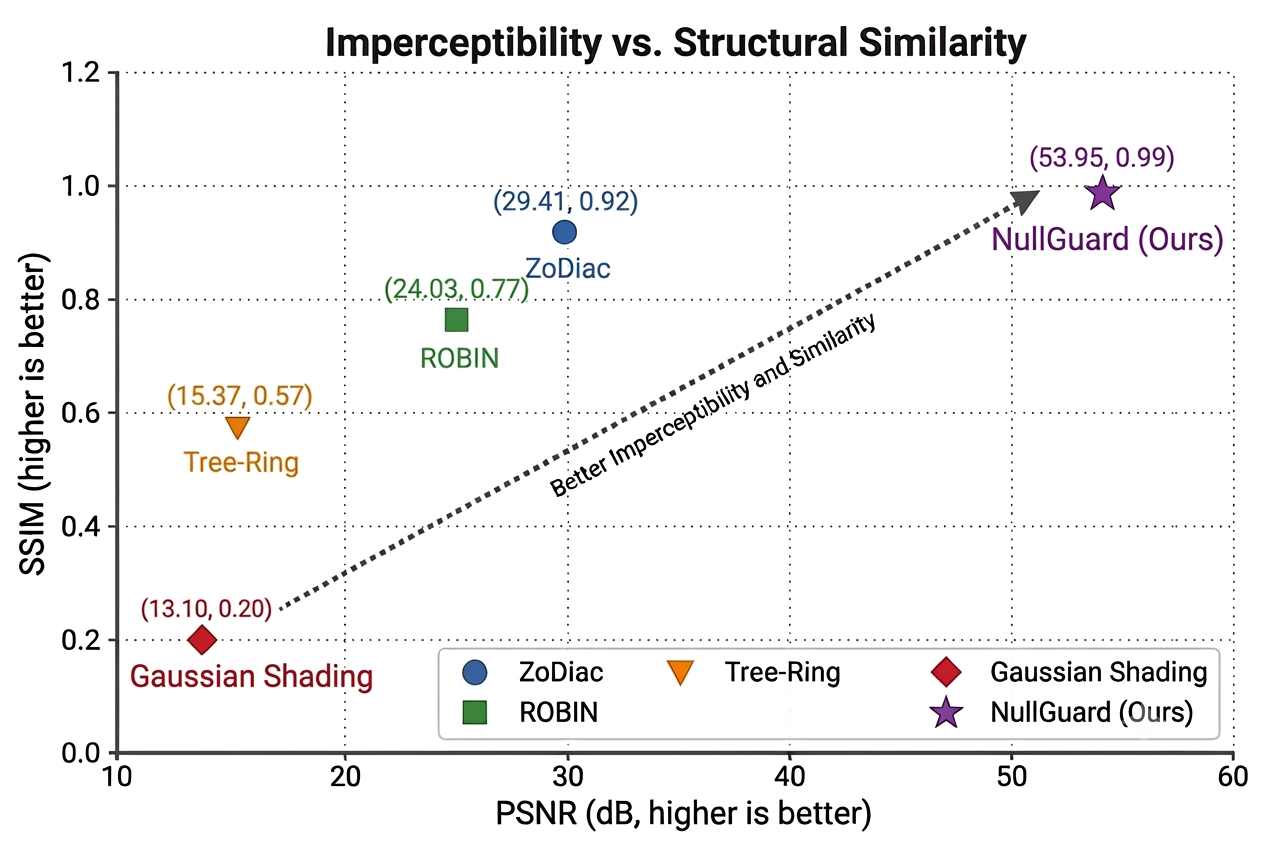}
      \vspace{1.9mm}
\caption{ Visual Fidelity Comparison of distinct Watermarking Methods.}
    \label{fig:teaser}
\end{wrapfigure}
The rise of text-to-image diffusion models has transformed creative workflows by enabling users to generate photorealistic and semantically rich images directly from text~\cite{chang2023muse,podell2023sdxl,ramesh2022hierarchical,rombach2022high,saharia2022photorealistic}, fueling adoption across digital art~\cite{huang2022draw,podell2023sdxl,wang2025diffusion}, entertainment~\cite{blattmann2023stable,blattmann2023align,ho2022video,xing2024survey}, advertising, and design. Yet, the same accessibility raises critical challenges around ownership, authenticity, and the potential for malicious use of synthetic content~\cite{d31, d32, d33, d34, d35, d36}, This has increased interest in provenance and traceability~\cite{ci2024ringid, huang2024robin, zhang2024attack}. Post hoc AI-image detectors offer a complementary route to synthetic-content authenticity detection~\cite{islam2025mexfic, d1, d2, d3, d4, d5, d6, d7, d8, d9, d10, d11, d12, d13, d14, d15, d16, d17, d18, d19, d20, d21}, whereas watermarking provides an embedded provenance signal that enables source-specific verification. Among the proposed solutions, invisible watermarking has emerged as a central mechanism for copyright protection, authorship verification, and user-level traceability~\cite{d22}. Current methods fall into three types: post-processing~\cite{cox2008digital,zhang2019robust}, which alters pixels but sacrifices robustness; fine-tuning~\cite{cui2025diffusionshield,fernandez2023stable,liu2023watermarking,xiong2023flexible,zhao2023recipe}, which modifies model weights and limits scalability; and latent-space watermarking~\cite{wen2023tree}, which preserves fidelity but may disrupt sampling. 

Recent works such as Tree-Ring~\cite{wen2023tree}, Stable Signature~\cite{fernandez2023stable}, and Gaussian Shading~\cite{yang2024gaussian} attempt to balance semantic alignment and imperceptibility. However, iterative denoising in many generative methods often introduces drift, which means the methods are unable to fully preserve the semantic alignment. This particular gap emphasizes the need for robust and semantically stable watermarking solutions. As illustrated in Fig.~\ref{fig:teaser}, current diffusion watermarking methods often incur substantial degradation in PSNR and SSIM, highlighting the difficulty of achieving both imperceptibility and robustness simultaneously.

To address this limitation, we introduce \emph{NullGuard}, a training-free watermarking framework that achieves substantially higher visual fidelity while maintaining reliable watermark verification.
We address the challenge of semantic drift in diffusion-based watermarking by introducing a latent-space embedding strategy that minimizes modification to the semantic content of the image. Moreover, rather than relying on full denoising simulation, \emph{NullGuard} minimally perturbs the clean latent embedding along a key-modulated null-space direction, ensuring high semantic fidelity without compromising prompt alignment. \emph{NullGuard} supports per-user cryptographic watermark personalization via key-derived orthogonal rotations, enabling scalable deployment in real-world multi-user scenarios. To boost robustness, we perform multi-band frequency decomposition of the keyed direction, splitting it into coordinated high-, mid-, and low-frequency components to distribute energy across resilient spectral channels. In addition, a likelihood-ratio segmentation (LRS)~\cite{benjamini1995controlling} masking stage selects low-impact latent pixels for safe injection; we then apply a Gauss–Newton pivot (GNP)~\cite{nocedal2006numerical} refinement constrained by this LRS perceptual mask to restrict updates to watermark-relevant regions, thereby preserving the original image content. Our approach ensures the resulting watermarked images are virtually indistinguishable from original images, both visually and semantically, effectively mitigating the drift observed in prior methods. In summary, our main contributions are as follows:

\begin{itemize}

  \item \textcolor{black}{ We introduce \emph{NullGuard}, a watermarking framework that embeds imperceptible signals in the \emph{spectral null-space} of pre-trained diffusion Jacobians.  A secret key produces an orthogonal rotation that personalizes the null-space basis, enabling scalable per-user provenance without fine-tuning or inference overhead.}

  \item \textcolor{black}{A lightweight, closed-form Gauss–Newton pivot constrained by a likelihood-ratio segmentation mask limits edits to watermark-relevant latent components, keeping PSNR $\ge$ $45$ dB while minimizing visual drift.}

  \item \textcolor{black}{ We derive a statistically calibrated keyed forward likelihood-gap test for watermark verification. The verifier compares forward-chain likelihood responses under the original text embedding and a key-shifted embedding, yielding reliable detection under JPEG compression and Gaussian noise.}
\end{itemize}

\section{Related Works}
\subsection{Diffusion Models and Latent Inversion}

Diffusion models have achieved remarkable success in high-fidelity image generation and now serve as a cornerstone in generative tasks such as text-to-image synthesis~\cite{avrahami2023spatext,nichol2021glide,podell2023sdxl,rombach2022high}, image editing~\cite{chen2024tino,cho2024noise,hertz2022prompt,mokady2023null}, and image restoration~\cite{xia2023diffir,yue2024efficient,islam2024loli,jiang2023low}. A prominent framework is the denoising diffusion probabilistic model (DDPM)~\cite{ho2020denoising}, which generates data by reversing a Markovian noising process where Gaussian noise is added progressively over $T$ steps based on a fixed scheduling. Latent diffusion models (LDMs)~\cite{rombach2022high} improve computational efficiency by performing the generative process in a compressed latent space, where an encoder $\mathcal{E}$ maps an image to a latent vector and a decoder $\mathcal{D}$ reconstructs the image. The generation proceeds by denoising a Gaussian prior latent $z_T$ toward $z_0$, which is then decoded into the image domain. DDIMs enable deterministic, non-Markovian sampling and inversion, allowing recovery of $z_0$ from generated images, which is critical for watermark verification.

\subsection{Image Watermarking in Diffusion Models}

In diffusion models, watermarking methods are mainly either post-processing or in-generation. Post-processing approaches embed the watermark after image synthesis using frequency-domain transforms such as DWT~\cite{xia1998wavelet} and DCT~\cite{miller2008digital}, or encoder-based schemes such as ~\cite{zhu2018hidden} and StegaStamp~\cite{tancik2020stegastamp}. Recent spectral-domain approaches such as SpecGuard~\cite{alam2025specguard} further improve robustness by embedding watermark information through wavelet-based spectral projection, achieving resilience against geometric, adversarial, and regeneration-based distortions.
 In-generation methods embed watermarks during generation by modifying model internals or latent variables, as seen in the Stable Signature~\cite{fernandez2023stable}, which fine-tunes the decoder for watermark extraction but limits scalability because each extra key bit demands an additional output neuron; thus, larger keyspaces require proportionally larger (re-trained) decoders. Lightweight techniques like Tree-Ring~\cite{wen2023tree} avoid retraining by modifying latent frequencies, though this can distort semantics and reduce generation diversity. Recent works such as Gaussian Shading~\cite{yang2024gaussian} and ZoDiac~\cite{zhang2024attack} improve fidelity and robustness, but still struggle with geometric distortions, control limitations, or high computational overhead.

\section{Proposed Method: NullGuard}

\begin{figure*}[!t]
    \centering
    \includegraphics[width=0.95\textwidth]{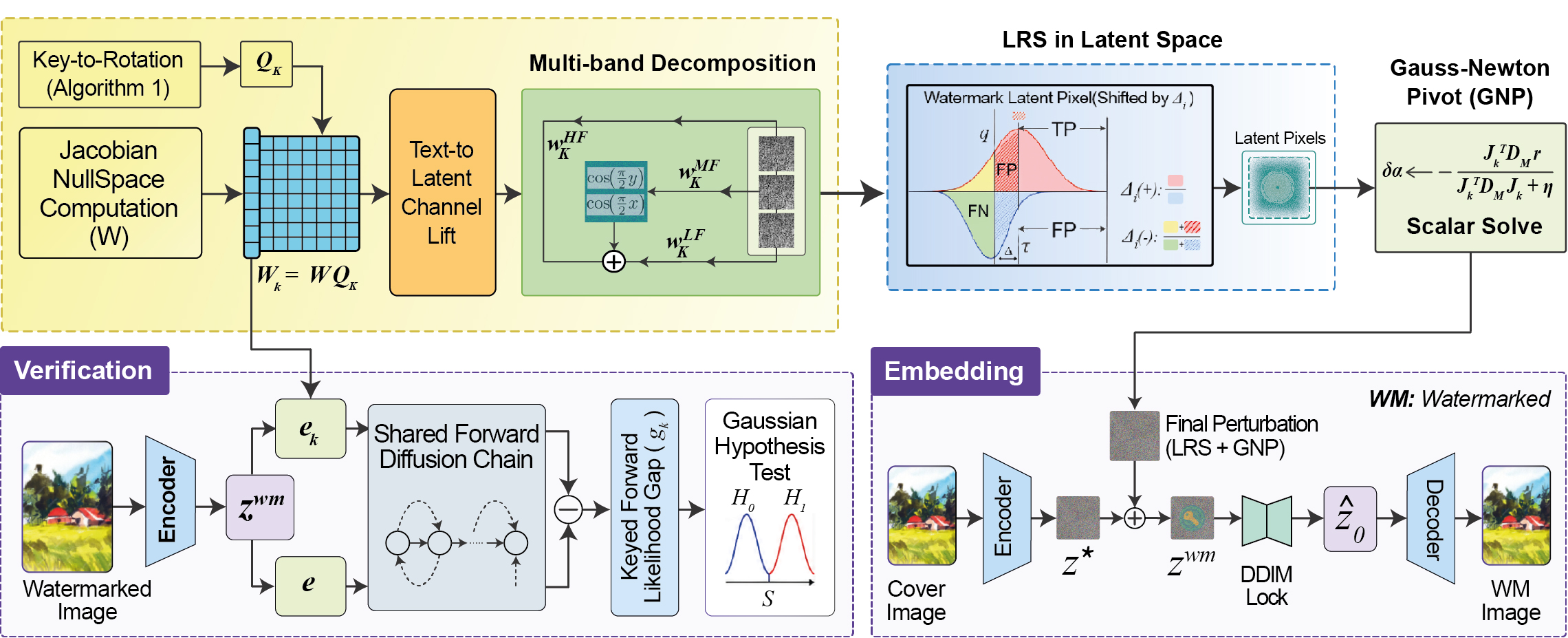}
    \vspace{0.20cm}
    \caption{{Overview of our \emph{NullGuard} Architecture.} For watermark fabrication, the null-space basis $W$ and the user-specific rotation matrix $Q_K$ define a keyed watermark direction. This direction is then converted into a latent carrier and refined through frequency re-weighting, likelihood-ratio segmentation (LRS), and semantics-preserving latent optimization. During verification, the suspect image is analyzed through a calibrated statistical test based on the keyed forward Likelihood gap.}
    \label{fig:nullguard}
\end{figure*}

Our \emph{NullGuard} is an invisible watermarking method that embeds robust, user-specific signals using a precomputed diffusion null-space and secret-key rotation. The central idea is to identify text-embedding directions to which the frozen diffusion model is weakly sensitive, rotate these directions with a user key, and use the resulting keyed direction to construct a low-distortion latent watermark. By restricting the perturbation to low-impact latent locations and controlling its perceptual strength, \emph{NullGuard} preserves image semantics while maintaining reliable watermark detection. We begin with the problem formulation, then describe the null-space construction, key rotation, embedding, and verification components.

\subsection{Problem Formulation}
\label{subsec:formulation}

The task of image watermarking in generative models is to embed a hidden signal into an image such that the signal is imperceptible to humans but reliably detectable by an authorized verifier. Given an image $x$, the embedding procedure produces a watermarked image $x^{wm}$ that should remain visually and semantically close to $x$. Verification then tests whether a suspect image contains the watermark associated with a user key $K$.

The desired watermarking system must satisfy three practical requirements. First, it must preserve \textit{invisibility}, meaning that watermark insertion should not noticeably alter visual quality or semantic content. Second, it must maintain \textit{robustness}, meaning that the watermark should remain detectable after common post-processing operations such as compression, noise, blur, and geometric transformations. Third, it must support \textit{user-specific verifiability}, meaning that different users can be assigned distinct, reproducible watermark signals derived from their own secret keys.

To avoid ambiguity and keep the method exposition concise, we fix the notation and terminology used throughout the paper. We denote the VAE latent space by $\mathcal{Z}$. For a clean image $x$, its encoded latent is denoted by $z_0\in\mathcal{Z}$, which corresponds to the diffusion endpoint used for watermark insertion. Symbols for images, latents, text embeddings, Jacobians, the aggregated sensitivity matrix, its SVD, and the semantics--null basis are summarized in Table~\textcolor{red}{1} of the Appendix. Acronyms such as SO($m$), WDR, LRS, and GNP are defined once in Table~\textcolor{red}{5} of the Supplementary Material and used consistently throughout the paper.

\subsection{Proposed Framework}
\label{subsec:components}

Our framework has four stages designed to satisfy the core goals of \emph{imperceptibility}, \emph{robustness}, and \emph{verifiability}: null-space construction, key-to-secret rotation, latent watermark embedding, and statistical verification.

\subsubsection{Null-Space Construction}
\emph{NullGuard} first precomputes a universal semantics--null basis $W$ from the frozen diffusion backbone. This basis is computed once and reused for all users and images. The motivation is that directions with low first-order sensitivity in the text-embedding space are less likely to change the semantic behavior of the diffusion model, making them suitable for imperceptible watermark construction.

Let $\varepsilon_{\theta}^{(f)}(z,t,e)$ denote the noise prediction of the frozen diffusion model $f$ at timestep $t$, latent input $z$, and text embedding $e$. In our implementation, $f$ is the selected pretrained diffusion backbone, and the basis is estimated using a subset of scheduler timesteps. For each selected timestep $t$, we sample a random latent probe $z_t$ and a random text embedding $e\in\mathbb{R}^{L\times d_e}$, where $L$ is the tokenizer sequence length and $d_e$ is the text-embedding dimension. We then define the scalar mean noise response as follows:
\begin{equation}
\small
\ell^{(f)}_t(z_t,e)
=
\frac{1}{C H W}
\mathbf{1}^{\top}
\operatorname{vec}
\left(
\varepsilon_{\theta}^{(f)}(z_t,t,e)
\right),
\end{equation}
and compute its token-averaged text sensitivity as follows:
\begin{equation}
\small
\mathbf{J}^{(f)}_{t}
=
\frac{1}{L}
\sum_{\ell=1}^{L}
\frac{\partial \ell^{(f)}_t(z_t,e)}
{\partial e_{\ell}}
\;\in\;
\mathbb{R}^{d_e}.
\end{equation}
where the gradient of the mean U-Net noise prediction is computed with respect to the full text embedding and then averaged over the token dimension.

Stacking these sensitivity vectors over the selected timesteps gives as follows:
\begin{equation}
\small
\mathcal{J}
=
\begin{bmatrix}
(\mathbf{J}^{(f)}_{t_1})^\top \\
(\mathbf{J}^{(f)}_{t_2})^\top \\
\vdots \\
(\mathbf{J}^{(f)}_{t_N})^\top
\end{bmatrix}
\in
\mathbb{R}^{N\times d_e},
\end{equation}
where $N$ is the number of sampled timesteps. We compute the singular value decomposition as \(\mathcal{J} = U\Sigma V^\top,\) and select the $m$ right singular vectors associated with the smallest singular values as follows:
\begin{equation}
\small
W
=
\bigl[
v_{d_e-m+1}\;\;
v_{d_e-m+2}\;\;
\cdots\;\;
v_{d_e}
\bigr]
\in
\mathbb{R}^{d_e\times m}.
\end{equation}
The columns of $W$ form the semantics--null basis. Since these directions have minimal measured influence on the mean diffusion noise response, they serve as low-sensitivity text-embedding axes for watermark construction.

\subsubsection{Key-to-Secret Rotation}
\label{par:key2rot}

We deterministically map a user key \(K\in\{0,1\}^{256}\) to a rotation
\(Q_K\in\mathrm{SO}(m)\) through a \emph{hash \(\rightarrow\) seed \(\rightarrow\) QR}
pipeline, as shown in Algorithm~\ref{alg:key2rot}. The key is first expanded with
SHAKE-256 to obtain a fixed-length 32-byte digest. Following the implementation, the
first 8 bytes of this digest are interpreted as a little-endian integer and used to seed a
deterministic pseudorandom generator. This generator samples a matrix
\(A\in[-1,1)^{m\times m}\), and QR decomposition~\cite{golub2013matrix} produces an
orthonormal factor \(Q\). If \(\det(Q)<0\), we flip the sign of the first column so that
\(\det(Q)=+1\), ensuring \(Q_K\in\mathrm{SO}(m)\).

Given the semantics--null basis \(W\in\mathbb{R}^{d_e\times m}\), the user-specific
basis is as follows:
\begin{equation}
W_K = WQ_K \in \mathbb{R}^{d_e\times m},
\qquad
w_K = \text{first column of } W_K.
\end{equation}
Because \(Q_K\) is orthogonal, it preserves norms and angles inside the null subspace.
Thus, the rotation reparameterizes the same low-sensitivity subspace without introducing
scale or shear, while making the selected direction user-specific and reproducible from
the secret key. The encoder and verifier only need to share \(K\); \(Q_K\) is regenerated
on demand and need not be stored. At this stage, \(w_K\in\mathbb{R}^{d_e}\) remains a
text-embedding direction. It is converted into a spatial latent carrier in the embedding
stage.

\begin{algorithm}[t]
\footnotesize
\caption{Key\,\(\rightarrow\)\,Rotation Matrix}
\label{alg:key2rot}
\begin{algorithmic}[1]
\STATE \textbf{Input:} user key \(K\), null-space dimension \(m\)
\STATE \textbf{Output:} rotation matrix \(Q_K\in\mathrm{SO}(m)\)
\STATE \(s \gets \texttt{SHAKE-256}(K,32)\) \COMMENT{32-byte digest}
\STATE \(\zeta \gets \mathrm{int}_{\mathrm{little}}(s_{1:8})\) \COMMENT{use first 8 bytes as seed}
\STATE Initialize deterministic PRNG with seed \(\zeta\)
\STATE \(A \gets 2\cdot \mathrm{PRNG.rand}(m,m)-1\) \COMMENT{\(A_{ij}\in[-1,1)\)}
\STATE \((Q,R) \gets \mathrm{QR}(A)\) \COMMENT{orthonormalize}
\IF{\(\det(Q)<0\)}
    \STATE \(Q_{:,1}\gets -Q_{:,1}\) \COMMENT{flip first column}
\ENDIF
\STATE \(Q_K \gets Q\)
\STATE \textbf{return} \(Q_K\)
\end{algorithmic}
\end{algorithm}

\subsubsection{Embedding}
The embedding stage converts the keyed text-space direction \(w_K\in\mathbb{R}^{d_e}\)
into a spatial latent watermark perturbation \(\Delta z\in\mathbb{R}^{C\times H\times W}\).
This is done in three steps before LRS and GNP refinement: first, \(w_K\) is lifted to the
latent grid by a deterministic channel-lift operator; second, the lifted carrier is shaped
into high-, mid-, and low-frequency components; third, a preliminary bump is constructed
to support LRS mask estimation and perceptual strength selection.

\vspace{0.15cm}
\noindent
\textbf{Text-to-Latent Channel Lift.}
The keyed direction \(w_K\) lies in the text-embedding space, whereas the watermark must be inserted into the VAE latent grid. Following the implementation, \emph{NullGuard} uses a fixed channel-lift operator \(\mathcal{L}_{C,H,W}:\mathbb{R}^{d_e}\rightarrow\mathbb{R}^{C\times H\times W}\). Specifically, a coordinate selector \(P_C\in\mathbb{R}^{C\times d_e}\) extracts the first \(C\) entries of \(w_K\), giving \(a_K=P_Cw_K\in\mathbb{R}^{C}\). This channel code is then broadcast over the spatial latent grid to form \(v_K=\mathcal{L}_{C,H,W}(w_K)\), with \([v_K]_{c,h,w}=[a_K]_c\). Thus, the user key determines a reproducible channel-wise latent code, while the spatial structure is introduced later through multi-band shaping, tiling, and LRS masking. This matches the implemented operation \(w_K[:C]\) followed by expansion to the latent tensor shape.

\noindent

\vspace{0.15cm} \noindent
\textbf{Multi-Band Frequency Shaping of the Watermark Bump.}
Given the lifted carrier \(v_K\in\mathbb{R}^{C\times H\times W}\), \emph{NullGuard} constructs a three-band latent template. The high-frequency component is obtained by applying the implementation's channel-wise Fourier masking operator \(\mathcal{H}_{\rho}\) to the lifted carrier and normalizing it as follows:
\begin{equation}
w_K^{\mathrm{HF}}
=
\frac{\mathcal{H}_{\rho}(v_K)}
{\|\mathcal{H}_{\rho}(v_K)\|_2+\varepsilon}.
\end{equation}

For the mid-frequency component, we use an analytic cosine field as follows:
\begin{equation}
\psi^{\mathrm{MF}}_{c,h,w}
=
\cos\left(\frac{\pi}{2}y_h\right)
\cos\left(\frac{\pi}{2}x_w\right),
\quad
x_w,y_h\in[-1,1],
\end{equation}
which is replicated across latent channels and normalized as follows:
\begin{equation}
w_K^{\mathrm{MF}}=\tfrac{\psi^{\mathrm{MF}}}{\|\psi^{\mathrm{MF}}\|_2+\varepsilon}.
\end{equation}

The low-frequency component is a quasi-DC latent field normalized as follows:
\begin{equation}
w_K^{\mathrm{LF}}
=
\frac{\mathbf{1}_{C\times H\times W}}
{\|\mathbf{1}_{C\times H\times W}\|_2+\varepsilon}.
\end{equation}


The final blended carrier is as follows:
\begin{equation}
\tilde{w}
=
(1-\beta_{\mathrm{MF}}-\beta_{\mathrm{LF}})w_K^{\mathrm{HF}}
+
\beta_{\mathrm{MF}}w_K^{\mathrm{MF}}
+
\beta_{\mathrm{LF}}w_K^{\mathrm{LF}},
\end{equation}
where
\begin{equation}
0\leq\beta_{\mathrm{MF}},\beta_{\mathrm{LF}},
\qquad
\beta_{\mathrm{MF}}+\beta_{\mathrm{LF}}\leq1.
\end{equation}

In the implementation, \(\beta_{\mathrm{MF}}\) and \(\beta_{\mathrm{LF}}\) are controlled by \texttt{MF\_WEIGHT} and \texttt{LF\_WEIGHT}, while the remaining weight is assigned to the high-frequency branch. This multi-band construction distributes watermark energy across complementary spectral ranges before tiling, LRS masking, and scalar payload refinement.

\vspace{0.15cm} \noindent
\textbf{Preliminary Bump and Perceptual Scaling.}
After constructing the blended carrier \(\tilde w\), \emph{NullGuard} applies a deterministic tiling mask \(T_s\in\{0,1\}^{C\times H\times W}\), where \([T_s]_{c,h,w}=1\) only when \(h\equiv0\pmod{s}\) and \(w\equiv0\pmod{s}\). This produces the sparse carrier \(T_s\odot\tilde w\), matching the implementation where watermark energy is inserted only at regularly latent locations.
Before final masked insertion, we build an unmasked pilot perturbation as follows:
\begin{equation}
\Delta z_p
=
\alpha_p
\frac{T_s\odot\tilde w}
{\|T_s\odot\tilde w\|_2+\varepsilon},
\end{equation}
where \(\alpha_p = 0.25\,\texttt{MAX\_SIGMA}\).
The pilot latent \(z^\star+\Delta z_p\) is used only to estimate the LRS mask in the next subsection. Once \(M\) is obtained, the final masked carrier becomes \(b_M=M\odot T_s\odot\tilde w\), and the final perturbation is parameterized as follows: 
\begin{equation}
\Delta z(\alpha)
=
\alpha
\frac{b_M}
{\|b_M\|_2+\varepsilon},
\end{equation}

The scalar payload \(\alpha\) is selected by bisection under an LPIPS budget. Following the implementation, the target threshold is entropy-adjusted as \(\tau_{\mathrm{LPIPS}}(x)=\texttt{TARGET\_LPIPS}\cdot\max(0.5,1.3-0.1\mathcal{H}(x))\), where \(\mathcal{H}(x)\) is the luminance entropy. The search selects the largest \(\alpha\in[0,\texttt{MAX\_SIGMA}]\) satisfying \(\mathrm{LPIPS}(D(z^\star+\Delta z(\alpha)),D(z^\star))\leq\tau_{\mathrm{LPIPS}}(x)\), where \(D(\cdot)\) is the VAE decoder. The resulting masked perturbation is then passed to the GNP refinement.

\vspace{0.15cm} \noindent
\textbf{Likelihood-Ratio Segmentation (LRS).}
Before GNP refinement, \emph{NullGuard} computes a binary mask
\(M\in\{0,1\}^{C\times H\times W}\) to identify latent locations that provide stable
support for watermark insertion. Let \(z^\star\) be the original latent and let
\(\Delta z_p\) be the preliminary unmasked perturbation obtained after text-to-latent
lifting, multi-band shaping, and tiling. The corresponding pilot latent is
\(z^{\mathrm{pre}}=z^\star+\Delta z_p\). Following the implementation, LRS treats the
pilot latent value as the observed response and the clean latent value as the location-wise
reference shift. Thus, for each latent voxel \(i\), we set
\(d_i=z^{\mathrm{pre}}_i\) and \(\Delta_i=z^\star_i\).

Under \(H_0:d_i\sim\mathcal{N}(0,\sigma^2)\) and
\(H_1:d_i\sim\mathcal{N}(\Delta_i,\sigma^2)\), the Gaussian log-likelihood ratio is
\(\Lambda_i=d_i\Delta_i/\sigma^2-\Delta_i^2/(2\sigma^2)\), where \(\sigma\) is the
fixed noise scale set by \texttt{SIGMA}. LRS then converts the magnitude of this score
into a two-sided tail probability,
\(p_i=2(1-\Phi(|\Lambda_i|))\), so locations with large likelihood-ratio magnitude are
favored regardless of sign.

We apply Benjamini--Hochberg thresholding at level \(q\). Sorting the
\(n=C\cdot H\cdot W\) scores as \(p_{(1)}\leq\cdots\leq p_{(n)}\), we choose the largest
\(j^\ast\) satisfying \(p_{(j^\ast)}\leq j^\ast q/n\) and set
\(\tau=p_{(j^\ast)}\); if no such index exists, \(\tau=0\). The mask is then
\(M_i=\mathbf{1}[p_i\leq\tau]\). Finally, this mask gates the blended and tiled carrier as
\(b_M=M\odot T_s\odot\tilde w\). In this way, LRS uses the pilot latent and clean-latent
reference to select stable latent support, while the final watermark perturbation is inserted
only through the selected masked carrier.

\vspace{0.15cm} \noindent
\textbf{Semantics-Preserving Scalar GNP Refinement.}
After LRS, \emph{NullGuard} obtains the binary mask \(M\in\{0,1\}^{C\times H\times W}\) and the blended carrier \(\tilde w\). The final watermark carrier is fixed as \(b_M=M\odot T_s\odot\tilde w\), where \(T_s\) is the deterministic tiling mask. For a scalar payload \(\alpha\), the perturbation is rebuilt as \(\Delta z(\alpha)=\alpha b_M/(\|b_M\|_2+\varepsilon)\). Thus, after LRS, the watermark support and carrier pattern remain fixed, and only the global strength \(\alpha\) is refined.

To refine \(\alpha\), \emph{NullGuard} applies a lightweight mask-aware Gauss--Newton pivot (GNP). The update uses the mask-complement weighting matrix \(D_M=\operatorname{diag}(1-\operatorname{vec}(M))\), so selected watermark voxels do not drive the semantic-consistency objective. Following the implementation, the surrogate scalar Jacobian is the lifted keyed channel direction \(j_K=\operatorname{vec}(\mathcal{L}_{C,H,W}(w_K))\). At iteration \(k\), with residual \(r_k=\operatorname{vec}(\Delta z(\alpha_k))\), the scalar update is as follow:
\begin{equation}
\delta\alpha_k
= -\frac{j_K^{\top} D_M r_k}
{j_K^{\top} D_M j_K + \frac{\eta}{k+1}}.
\end{equation}

We then set \(\alpha_{k+1}=\alpha_k+\delta\alpha_k\) and rebuild \(\Delta z\) using the same fixed carrier \(b_M\). This refinement solves only a one-dimensional damped least-squares problem, leaving the diffusion model, VAE, null-space basis, and watermark support unchanged.

\begin{algorithm}[t]
\footnotesize
\caption{\emph{NullGuard} Watermark Embedding and Scalar GNP Refinement}
\label{alg:latent_refine}
\begin{algorithmic}[1]
\STATE \textbf{Input:} clean latent \(z^{\star}\), key \(K\), LRS mask \(M\), initial scalar \(\alpha\), iterations \(N\), regulariser \(\eta\)
\STATE \textbf{Output:} watermarked latent \(z^{\mathrm{wm}}\)

\STATE \(w_K \leftarrow \mathrm{first\_col}(WQ_K)\)
\COMMENT{keyed text-space null direction}

\STATE \(v_K \leftarrow \mathcal{L}_{C,H,W}(w_K)\)
\COMMENT{text-to-latent channel lift}

\STATE \(\bigl(w_K^{\mathrm{HF}},w_K^{\mathrm{MF}},w_K^{\mathrm{LF}}\bigr)
\leftarrow \mathrm{BandDecompose}(v_K)\)

\STATE \(\tilde w \leftarrow
(1-\beta_{\mathrm{MF}}-\beta_{\mathrm{LF}})w_K^{\mathrm{HF}}
+\beta_{\mathrm{MF}}w_K^{\mathrm{MF}}
+\beta_{\mathrm{LF}}w_K^{\mathrm{LF}}\)

\STATE \(b_M \leftarrow M\odot T_s\odot \tilde w\)
\COMMENT{LRS-gated and tiled carrier}

\STATE \(\Delta z \leftarrow
\alpha\, b_M/(\|b_M\|_2+\varepsilon)\)

\STATE \(D_M \leftarrow
\operatorname{diag}\!\left(1-\operatorname{vec}(M)\right)\)
\label{alg:latent_refine:defineD}
\COMMENT{zero weight on selected watermark voxels}

\STATE \(j_K \leftarrow
\operatorname{vec}\!\left(\mathcal{L}_{C,H,W}(w_K)\right)\)
\COMMENT{surrogate scalar Jacobian}

\FOR{\(k=1\) to \(N\)}
    \STATE \(r \leftarrow \operatorname{vec}(\Delta z)\)
    \label{alg:latent_refine:residual}

    \STATE \(\displaystyle
    \delta\alpha \leftarrow
    -\frac{j_K^\top D_M r}
    {j_K^\top D_M j_K+\eta/(k+1)}
    \)
    \label{alg:latent_refine:update}

    \STATE \(\alpha \leftarrow \alpha+\delta\alpha\)

    \STATE \(\Delta z \leftarrow
    \alpha\, b_M/(\|b_M\|_2+\varepsilon)\)
    \label{alg:latent_refine:rebuild}
\ENDFOR

\STATE \(z^{\mathrm{wm}}\leftarrow z^\star+\Delta z\)

\STATE \textbf{return} \(z^{\mathrm{wm}}\)
\end{algorithmic}
\end{algorithm}

\textit{(i) Semantic Consistency.}
The scalar GNP refinement suppresses unintended latent drift outside the watermark
support. In Algorithm~\ref{alg:latent_refine}, the diagonal matrix
\(D_M=\operatorname{diag}(1-\operatorname{vec}(M))\) assigns zero weight to latent
voxels selected by LRS and unit weight to the remaining voxels. Therefore, the local
least-squares objective optimized by the scalar update is as follows:
\begin{equation}
\min_{\delta\alpha}
\;
\frac{1}{2}
\left\|
D_M^{1/2}
\left(r_k+j_K\delta\alpha\right)
\right\|_2^2
+
\frac{\eta_k}{2}(\delta\alpha)^2 .
\end{equation}
This objective penalizes residual changes only outside the LRS-selected watermark
locations. Equivalently, it targets the masked semantic drift as follows:
\begin{equation}
\left\|
(1-M)\odot (z^{\mathrm{wm}}-z^\star)
\right\|_2^2 .
\end{equation}
Thus, the refinement is driven by non-watermark latent regions, helping preserve the
semantic content of the original image while keeping the watermark support fixed.

\textit{(ii) Watermark Support Preservation.}
The LRS mask \(M\) determines the latent locations where watermark energy may be inserted. During scalar GNP refinement, the masked carrier \(b_M=M\odot T_s\odot\tilde w\) is kept fixed, and only the global payload strength \(\alpha\) is updated through \(\Delta z(\alpha)=\alpha b_M/(\|b_M\|_2+\varepsilon)\). Therefore, the refinement cannot introduce watermark energy outside the selected LRS and tiling support. The selected watermark voxels are excluded from the semantic-consistency objective through \(D_M\), so the update is driven only by non-watermark regions. While the magnitude inside the watermark support may scale with \(\alpha\), the support and carrier pattern remain unchanged.

Combining LRS-based support selection with scalar GNP refinement keeps the watermark spatially constrained while allowing a small adjustment of its global strength. After refinement, when \texttt{keep\_pixels=True}, \emph{NullGuard} applies a final zero-noise lock-in step: the refined latent \(z^{\mathrm{wm}}\) is passed through one scheduler step with zero added noise and a zero text embedding. This propagates the optimized perturbation into the final latent \(\hat z_0\) without introducing a new semantic prompt, after which the final image is decoded.

\subsection{Verification via Keyed Forward Likelihood Gap}
\label{sec:verification}
Given a suspect image, we first VAE-encode it into
\(z^{\mathrm{wm}}\in\mathbb{R}^{C\times H\times W}\). For a claimed user key \(K\),
the verifier reconstructs the keyed direction \(w_K=\mathrm{first\_col}(W_K)\) and forms
a keyed text embedding by broadcasting \(w_K\) across the text-token dimension, i.e.,
\(e_K=e+\mathrm{broadcast}(w_K)\), following the implementation. The frozen diffusion
model is then evaluated along the same forward diffusion chain under the original text
embedding \(e\) and the keyed embedding \(e_K\). Since both evaluations share the same
latent input, scheduler, and model parameters, key-independent prediction components
largely cancel in the difference.

We define the verification statistic as a keyed forward likelihood gap
\(\mathcal{G}_K\), obtained by comparing the forward-chain likelihood responses under
\(e_K\) and \(e\). A correctly watermarked image is expected to yield a larger
key-consistent gap than random keys. We calibrate the null variability once using random
keys, setting \(\sigma_0=\mathrm{Std}[\mathcal{G}_K]\), and test the normalized statistic
\(S=\mathcal{G}_K/\sigma_0\). The watermark is accepted when the calibrated test statistic
passes the target false-positive threshold. Under key search, the verifier can additionally
compare the claimed key against server-chosen decoy keys and accept only when the claimed
key obtains the strongest response by a fixed margin.

\section{Experiments}
\subsection{Experimental Setup}

\subsubsection{Datasets.} For each domain, we randomly sample 500 images from widely-used benchmarks: \textbf{MS-COCO}~\cite{lin2014microsoft}, and \textbf{DiffusionDB}~\cite{diffusiondb}.

\subsubsection{NullGuard Configuration}
All experiments use the \texttt{stable-diffusion-2-1-base} checkpoint in half precision on a single NVIDIA GPU. Unless otherwise stated, generation uses 50 DDPM denoising steps; when \texttt{keep\_pixels}=true, \emph{NullGuard} instead applies a single zero-noise lock-in step to propagate the optimized latent perturbation while preserving the original image content. A universal 8D null-space basis (\texttt{NULLSPACE\_DIM}=8) is precomputed from the frozen backbone and rotated with a 256-bit user key to obtain \(W_K=WQ_K\), where \(Q_K\in\mathrm{SO}(8)\) is generated by Algorithm~\ref{alg:key2rot}. We set \(\sigma_{\mathrm{LRS}}=3.2{\times}10^{-3}\) and select the payload strength \(\alpha\) by LPIPS-bounded bisection over \([0,M_\sigma]\), with \(M_\sigma=8.0{\times}10^{-4}\) and \(\tau_{\mathrm{LPIPS}}=0.008\). The pilot perturbation uses \(\alpha_p=0.25\,\texttt{MAX\_SIGMA}\) for LRS mask estimation. The multi-band carrier uses weights \(0.4{:}0.4\) for \(\beta_{\mathrm{MF}}{:}\beta_{\mathrm{LF}}\), with the remaining weight assigned to the high-frequency branch, and is tiled with \(\texttt{TILE\_SIZE}=2\). After LRS masking, a lightweight scalar GNP stabilization step is run for 20 iterations with \(\eta=5{\times}10^{-4}\). Verification is performed using a 20-step keyed forward likelihood-gap test, calibrated with dataset-specific null variability \(\sigma_0\).

\begin{table*}[t]
\centering
\caption{
{Image quality and watermark detection performance of \emph{NullGuard} versus SOTA methods}, where the best value from SOTA is in \colorbox{gray!35}{gray} and ours in \colorbox{green!15}{green}. We report average PSNR, SSIM, and LPIPS for the watermarked images before any attack (\emph{Clean}), and WDR under common post-attack distortions: brightness, contrast, JPEG compression, Gaussian noise, Gaussian blur, BM3D filtering, neural compression attacks (Bmshj18, Cheng20), diffusion-space inversion (Zhao23), the combined ``All w/o Rot.'' setting, and 90$^\circ$ rotation.}
\vspace{0.3cm}
\label{tab:benchmark_1}

\scriptsize
\renewcommand{\arraystretch}{1.0}
\setlength{\tabcolsep}{2.0pt}

\begin{adjustbox}{max width=\textwidth,center}
\begin{tabular}{@{}l|l|ccc|c|*{11}{c}@{}}
\hline
& \multirow{2}{*}{\textbf{Method}}
& \multicolumn{3}{c|}{\textbf{Image Quality}}
& \multirow{2}{*}{\textbf{Clean}}
& \multicolumn{11}{c}{\textbf{WDR (Post-Attack)}} \\
\cline{3-5} \cline{7-17}
&& PSNR$\uparrow$ & SSIM$\uparrow$ & LPIPS$\downarrow$
&& Bright & Contr. & JPEG
& \makecell{G-\\Noise}
& \makecell{G-\\Blur}
& BM3D
& \makecell{Bmshj\\18}
& \makecell{Cheng\\20}
& \makecell{Zhao\\23}
& \makecell{All w/o\\Rot.}
& \makecell{Rot.\\90$^\circ$} \\
\hline

\multirow{7}{*}{\rotatebox{90}{MS-COCO}}
& DwtDct      & 37.88 & 0.97 & 0.02 & 0.790 & 0.000 & 0.000 & 0.000 & 0.687 & 0.156 & 0.000 & 0.000 & 0.000 & 0.000 & 0.000 & 0.000  \\
& DwtDctSvd   & 38.06 & 0.98 & 0.02 & \cellcolor{Gray}1.000 & 0.098 & 0.100 & 0.746 & \cellcolor{Gray}0.998 & \cellcolor{Gray}1.000 & 0.452 & 0.016 & 0.032 & 0.124 & 0.000 & 0.000  \\
& RivaGAN     & 40.57 & 0.98 & 0.04 & \cellcolor{Gray}1.000 & \cellcolor{Gray}0.996 & \cellcolor{Gray}0.984 & \cellcolor{Gray}1.000 & \cellcolor{Gray}1.000 & \cellcolor{Gray}1.000 & 0.974 & 0.010 & 0.010 & 0.032 & 0.000 & 0.000  \\
& SSL         & 41.81 & 0.98 & 0.06 & \cellcolor{Gray}1.000 & \cellcolor{Gray}0.992 & \cellcolor{Gray}0.996 & 0.046 & 0.038 & \cellcolor{Gray}1.000 & 0.000 & 0.000 & 0.000 & 0.000 & 0.000 & \cellcolor{Gray}0.952  \\
& CIN         & 41.77 & 0.98 & 0.02 & \cellcolor{Gray}1.000 & \cellcolor{Gray}1.000 & \cellcolor{Gray}1.000 & 0.944 & \cellcolor{Gray}1.000 & \cellcolor{Gray}1.000 & 0.580 & 0.662 & 0.666 & 0.478 & 0.000 & 0.216 \\
& StegaStamp  & 28.64 & 0.91 & 0.13 & \cellcolor{Gray}1.000 & \cellcolor{Gray}0.998 & \cellcolor{Gray}0.998 & \cellcolor{Gray}1.000 & \cellcolor{Gray}0.998 & \cellcolor{Gray}1.000 & 0.998 & \cellcolor{Gray}0.998 & \cellcolor{Gray}1.000 & 0.286 & 0.002 & 0.000 \\
& ZoDiac      & 29.41 & 0.92 & 0.09
& \cellcolor{gray!20}0.998 & \cellcolor{gray!20}0.998 & \cellcolor{gray!20}0.998
& \cellcolor{gray!20}0.992 & \cellcolor{gray!20}0.996 & \cellcolor{gray!20}0.996
& \cellcolor{gray!20}0.994 & \cellcolor{gray!20}0.992 & \cellcolor{gray!20}0.986
& \cellcolor{gray!20}0.988 & \cellcolor{gray!20}0.510 & 0.538 \\
\hline
& \textbf{\cellcolor{green!15}NullGuard}
& \cellcolor{green!15}53.95
& \cellcolor{green!15}0.999
& \cellcolor{green!15}0.008
& \cellcolor{green!15}0.999
& \cellcolor{green!15}1.000
& \cellcolor{green!15}1.000
& \cellcolor{green!15}0.998
& \cellcolor{green!15}0.996
& \cellcolor{green!15}0.998
& \cellcolor{green!15}0.998
& \cellcolor{green!15}0.998
& \cellcolor{green!15}0.996
& \cellcolor{green!15}0.990
& \cellcolor{green!15}0.732
& \cellcolor{green!15}0.740 \\
\hline
\hline

\multirow{7}{*}{\rotatebox{90}{DiffusionDB}}
& DwtDct      & 37.77 & 0.96 & 0.02 & 0.690 & 0.000 & 0.000 & 0.000 & 0.574 & 0.224 & 0.000 & 0.000 & 0.000 & 0.000 & 0.000 & 0.000 \\
& DwtDctSvd   & 37.84 & 0.97 & 0.02 & \cellcolor{Gray}0.998 & 0.088 & 0.088 & \cellcolor{Gray}0.812 & \cellcolor{Gray}0.982 & \cellcolor{Gray}0.996 & 0.686 & 0.014 & 0.030 & 0.116 & 0.000 & 0.000 \\
& RivaGAN     & 40.60 & 0.98 & 0.04 & 0.974 & 0.932 & 0.932 & 0.898 & 0.958 & 0.966 & 0.858 & 0.008 & 0.004 & 0.024 & 0.000 & 0.000  \\
& SSL         & 41.84 & 0.98 & 0.06 & \cellcolor{Gray}0.998 & 0.990 & \cellcolor{Gray}0.996 & 0.040 & 0.030 & \cellcolor{Gray}1.000 & 0.000 & 0.000 & 0.000 & 0.000 & 0.000 & \cellcolor{Gray}0.898  \\
& CIN         & 39.99 & 0.98 & 0.02 & \cellcolor{Gray}1.000 & \cellcolor{Gray}1.000 & \cellcolor{Gray}1.000 & 0.942 & \cellcolor{Gray}0.998 & \cellcolor{Gray}0.998 & 0.624 & 0.662 & 0.660 & 0.498 & 0.002 & 0.212 \\
& StegaStamp  & 28.51 & 0.90 & 0.13 & \cellcolor{Gray}1.000 & \cellcolor{Gray}0.998 & \cellcolor{Gray}0.998 & \cellcolor{Gray}1.000 & \cellcolor{Gray}0.998 & \cellcolor{Gray}0.998 & \cellcolor{Gray}1.000 & \cellcolor{Gray}0.996 & \cellcolor{Gray}0.998 & 0.302 & 0.002 & 0.000 \\
& ZoDiac      & 29.18 & 0.92 & 0.07
& \cellcolor{gray!20}1.000 & \cellcolor{gray!20}0.998 & \cellcolor{gray!20}0.998
& \cellcolor{gray!20}0.994 & \cellcolor{gray!20}0.998 & \cellcolor{gray!20}1.000
& \cellcolor{gray!20}1.000 & \cellcolor{gray!20}0.994 & \cellcolor{gray!20}0.992
& \cellcolor{gray!20}0.988 & \cellcolor{gray!20}0.548 & 0.558 \\
\hline
& \textbf{\cellcolor{green!15}NullGuard}
& \cellcolor{green!15}54.10
& \cellcolor{green!15}0.999
& \cellcolor{green!15}0.008
& \cellcolor{green!15}1.000
& \cellcolor{green!15}1.000
& \cellcolor{green!15}1.000
& \cellcolor{green!15}0.998
& \cellcolor{green!15}0.994
& \cellcolor{green!15}0.998
& \cellcolor{green!15}1.000
& \cellcolor{green!15}1.000
& \cellcolor{green!15}0.996
& \cellcolor{green!15}0.994
& \cellcolor{green!15}0.778
& \cellcolor{green!15}0.781 \\
\hline
\end{tabular}
\end{adjustbox}

\end{table*}


\begin{table}[t]
\centering \footnotesize 
\setlength{\tabcolsep}{10.0pt}
\renewcommand{\arraystretch}{1.0}
\caption{Effect of the lock-in denoising step count on image quality
(PSNR↑) and WDR↑ of our \emph{NullGuard} on the MS-COCO split. ``Rotation'' and ``Zhao23'' are two of the hardest attacks; ``All w/o $\circlearrowright$'' \text{is the average WDR over all non-rotational attacks.}}
\vspace{0.3cm}
\begin{tabular}{l|c|c|ccc}
\hline
\textbf{Denoising} & \multirow{3}{*}{\textbf{PSNR↑}} & \multicolumn{4}{c}{\textbf{WDR↑ before and after attack}} \\
\cline{3-6}
\textbf{Steps} &  & \textbf{Pre} & \multicolumn{3}{c}{\textbf{Post-Attacks}}\\\cline{4-6}

\textbf{($T$)} &&\textbf{Attack}& \textbf{Rotation} & \textbf{Zhao23} & \textbf{All w/o $\circlearrowright$} \\
\hline
50 & 28.1 & 0.999 & 0.80 & 0.997 & 0.78\\
10 & 42.8 & 0.999 & 0.78 & 0.995 & 0.76\\
\rowcolor{green!15} 1\;(\textbf{default}) & 53.9 & 0.999 & 0.74 & 0.990 & 0.73\\
0  & 54.4 & 0.975 & 0.32 & 0.820 & 0.05\\
\hline
\end{tabular}
\label{tab:stepseffect}
\vspace{-0.3cm}
\end{table}

\subsubsection{Watermarking Baselines}
\label{sec:experiments}
We benchmark \emph{NullGuard} against six prior watermarking approaches. Two frequency-domain classical methods, \emph{DwtDct} and \emph{DwtDctSvd}~\cite{shih2017digital}, are included. We also evaluate four learned watermarking models: \emph{RivaGAN}~\cite{zhang2019robust}, \emph{SSL}~\cite{fernandez2022watermarking}, \emph{CIN}~\cite{ma2022towards},  \emph{StegaStamp}~\cite{tancik2020stegastamp} and \emph{ZoDiac}~\cite{zhang2024attack}. These baselines offer a range of techniques, including adversarial training, invertible transformations, and attention mechanisms. Following prior protocols, we use 32-bit messages for \emph{DwtDct}, \emph{DwtDctSvd}, \emph{RivaGAN}, \emph{SSL}, and \emph{CIN}, and 96-bit messages for \emph{StegaStamp}. Detection thresholds are set at \( p < 0.01 \), requiring correct detection on $24/32$ or $61/96$ bits, respectively~\cite{zhao2023generative} in StegaStamp.

\subsubsection{Image Quality and Robustness}
 \begin{wrapfigure}{r}{0.50\textwidth}
    \centering \vspace{-2.0cm}
    \includegraphics[
        width=0.50\textwidth,
        keepaspectratio
    ]{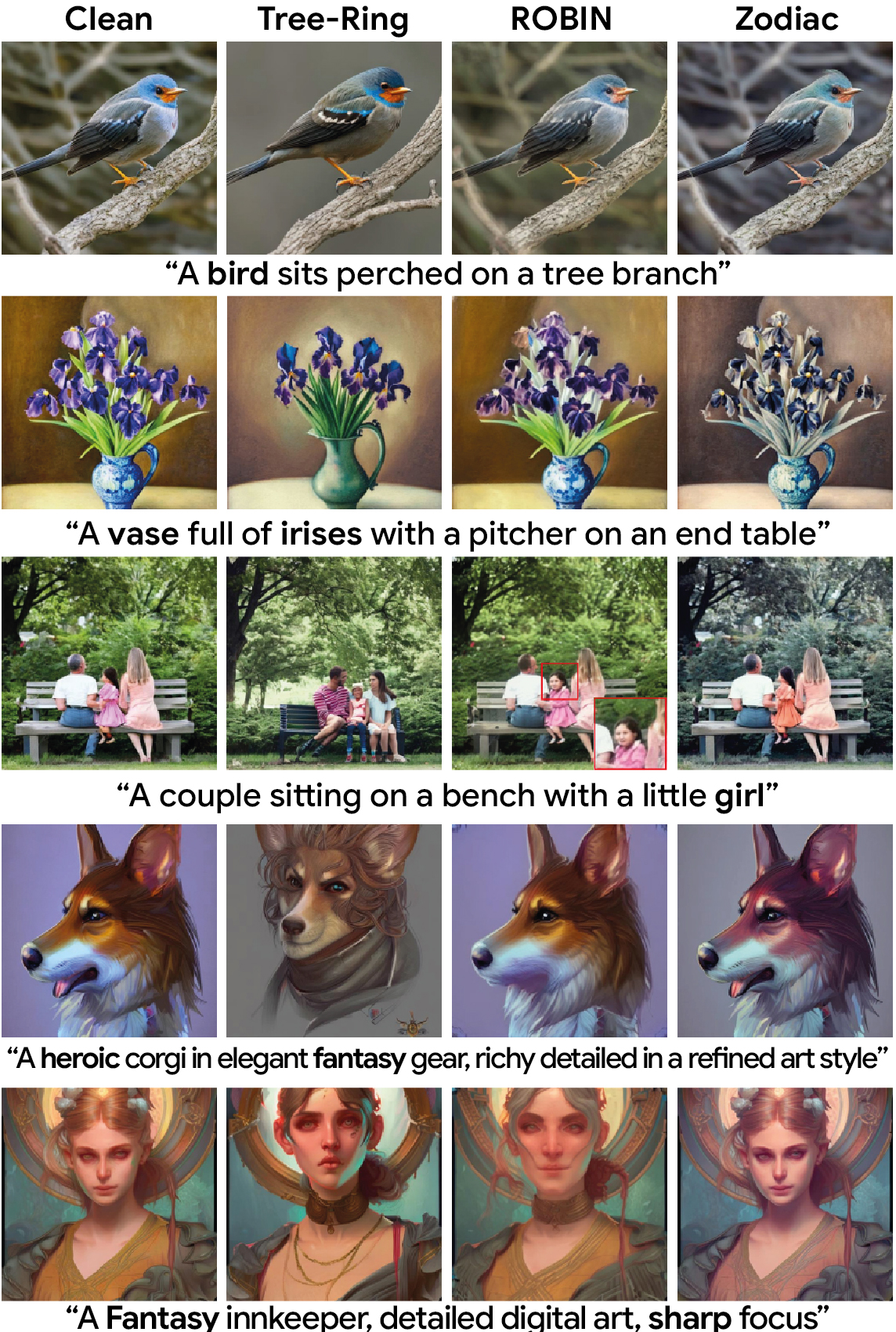}
    \vspace{0.1cm}
    \caption{Qualitative results of methods on the DiffusionDB dataset.}
    \vspace{-0.7cm}
    \label{fig:ptmarkresult}
\end{wrapfigure}

\subsubsection{Adversarial Transformations.} To assess robustness, we evaluate each method under a diverse set of adversarial image manipulations commonly used in the literature~\cite{zhao2023generative, ding2024waves}. These transformations include brightness and contrast adjustments (scaling factor = 0.5), JPEG compression (quality = 50), 90-degree image rotation, additive Gaussian noise with standard deviation \( \sigma = 0.05 \), Gaussian blur with kernel size 5 and \( \sigma = 1 \), BM3D denoising with \( \sigma = 0.1 \), VAE-based compression~\cite{balle2018variational, cheng2020learned}, and stable diffusion-based image regeneration~\cite{alam2025saliency, zhao2023recipe}.

\subsubsection{Evaluation Metrics.}
We report image quality using PSNR, SSIM~\cite{wang2004image}, and LPIPS~\cite{zhang2018unreasonable}, where higher PSNR/SSIM and lower LPIPS indicate better perceptual fidelity. For robustness, we use Watermark Detection Rate (WDR), equivalent to True Positive Rate.

\subsection{Experimental Results}
Table~\ref{tab:benchmark_1} shows that \emph{NullGuard} consistently achieves the best perceptual quality across MS-COCO and DiffusionDB, with PSNR $\ge$ 54 dB, SSIM $\approx$ 0.999, and LPIPS $\le$ 0.008. On MS-COCO, it outperforms CIN by over 12 dB in PSNR while preserving semantic fidelity. Unlike StegaStamp and ZoDiac, which introduce visible artifacts, \emph{NullGuard}’s watermarks remain visually and perceptually imperceptible.
\begin{wrapfigure}{r}{0.50\textwidth}
    \centering
    \vspace{-0.4cm}
    \includegraphics[
        width=0.50\textwidth,
        keepaspectratio
    ]{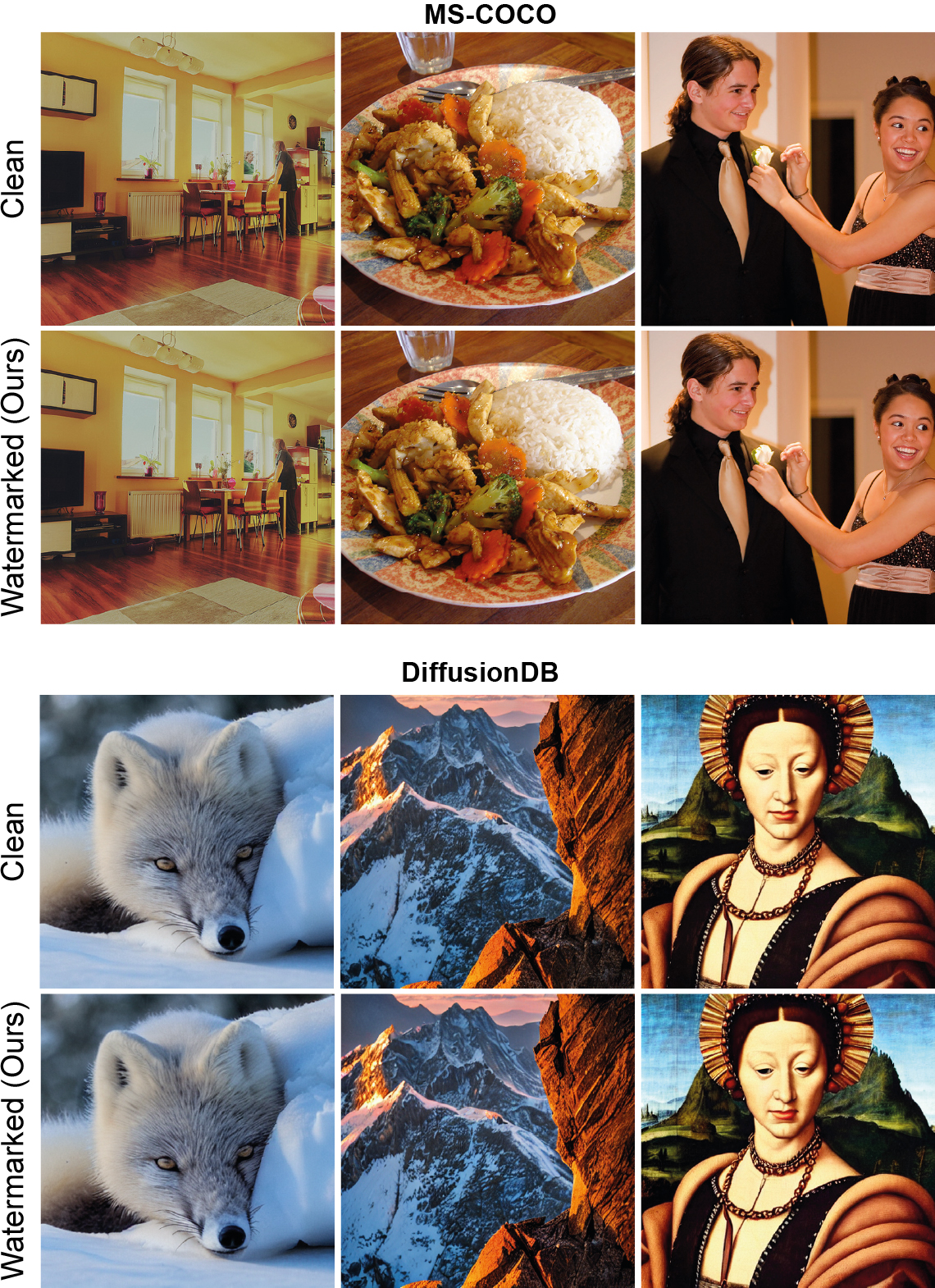}\vspace{0.25cm}
    \caption{Qualitative results of \emph{NullGuard} on the MS-COCO and DiffusionDB datasets.}
    \label{fig:nullguardresults}
    \vspace{-1.2cm}
\end{wrapfigure}

\emph{NullGuard} also demonstrates strong robustness under diverse image attacks. It maintains WDR $\ge$ 0.998 under JPEG compression and Gaussian blur, and 0.990 under the strong Zhao23 regeneration attack. It further sustains high WDRs under combined distortions and rotation, outperforming all baselines. As shown in Table~\ref{tab:stepseffect}, this robustness arises from a single-step lock-in refinement that efficiently propagates watermark signals while minimizing image alteration. Removing this step reduces WDR significantly, while increasing it harms visual quality. These results highlight \emph{NullGuard}’s ability to balance fidelity and resilience without retraining or model modification.

\subsubsection{Qualitative Results}

\subsubsection{Varying the Attack Strength}
Figures~\ref{fig:ptmarkresult} and~\ref{fig:nullguardresults} illustrate the visual quality and semantic consistency of watermarked images produced by \emph{NullGuard} compared to SOTA methods. The results of Figure~\ref{fig:ptmarkresult} are fetched from a prior study~\cite{wang2025pt}.
Qualitative results produced by the SOTA methods on both the MS-COCO~\cite{lin2014microsoft} and DiffusionDB~\cite{diffusiondb} datasets are presented in Figure~\ref{fig:ptmarkresult}. The upper three rows show images generated from MS-COCO prompts using clean, Tree-Ring, ROBIN, and ZoDiac methods. In many cases, existing watermarking techniques introduce visible degradation or semantic drift, especially in fine-grained textures and facial details. In contrast, our method preserves both visual fidelity and prompt alignment, with minimal perceptual artifacts.

\begin{table*}[t]
\centering \footnotesize
\setlength{\tabcolsep}{3.5pt}
\caption{PSNR of attacked watermarked images and WDR of ZoDiac and StegaStamp under varying \emph{Brightness} (left) and \emph{Contrast} (right) strengths from 0.2 to 1.0 (no attack).}
\vspace{0.3cm}
\begin{tabular}{lccccccc|ccccc}
\hline
 & \textbf{Detection} & \multirow{2}{*}{\textbf{FPR↓}} &\multicolumn{5}{c|}{\textbf{WDR under Brightness Factor of}}  & \multicolumn{5}{c}{\textbf{WDR under Contrast Factor of}} \\ \cline{4-13}

&\textbf{Threshold} &  & \textbf{0.2} & \textbf{0.4} & \textbf{0.6} & \textbf{0.8} & \textbf{1.0} &  \textbf{0.2} & \textbf{0.4} & \textbf{0.6} & \textbf{0.8} & \textbf{1.0} \\
\hline
\textbf{PSNR} & -- & -- & 11.41 & 14.56 & 27.95 & 33.58 & 100.0 & 14.54 & 23.03 & 30.56 & 36.57 & 100.0 \\ \hline
StegaStamp &(61/96) & 0.056 & 0.852 & 0.988 & 1.0 & 1.0 & 1.0 & 0.730 & 0.980 & 1.0 & 1.0 & 1.0 \\
StegaStamp &(60/96) & 0.094 & 0.890 & 1.0 & 1.0 & 1.0 & 1.0 & 0.768 & 0.998 & 1.0 & 1.0 & 1.0 \\
ZoDiac & $p^*=0.95$ & 0.032 & 0.994 & 0.994 & 0.998 & 0.998 & 0.998 & 0.990 & 0.996 & 0.998 & 0.998 & 0.998 \\
ZoDiac & $p^*=0.90$ & 0.062 & 0.996 & 0.998 & 0.998 & 0.998 & 0.998 & 0.994 & 0.998 & 0.998 & 0.998 & 0.998 \\
\hline
\textbf{NullGuard} & $p^*=0.90$ & 0.060 
 & 1.000 & 1.000 & 1.000 & 1.000 & 1.000 
 & 1.000 & 1.000 & 1.000 & 1.000 & 1.000 \\
\hline
\end{tabular}
\label{tab:attack_strength}
\end{table*}

The lower two rows of Figure~\ref{fig:ptmarkresult} highlight challenging artistic prompts from DiffusionDB. \emph{NullGuard} consistently produces watermarked images that remain faithful to the original generation in color, composition, and subject detail, demonstrating robustness across styles and content types.

\begin{figure*}[!t]
    \centering
\includegraphics[width=1.0\columnwidth]{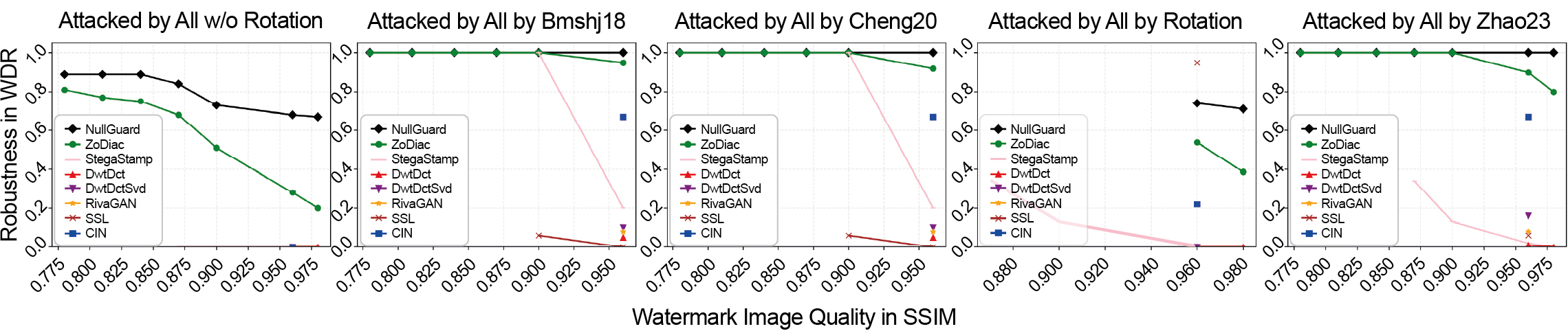} 
\vspace{0.05cm}
        \caption{Trade-off between the watermarked image quality (SSIM) and the WDR on the MS-COCO dataset. The image quality is controlled by thresholds $s^* \in {[0.8, 0.98]}$, and the robustness is evaluated post-attack with four advanced attack methods.}
    \label{fig:ssim_tradeoff}
\end{figure*}
Figure~\ref{fig:nullguardresults} further showcases side-by-side comparisons of clean and watermarked images from our method on both datasets. For each example, the watermarked image remains nearly indistinguishable from the original, confirming that our latent-space embedding and semantic preservation mechanism introduce no visible distortions. These examples visually support the quantitative results reported earlier, highlighting \emph{NullGuard}'s ability to maintain high fidelity while embedding a robust and invisible watermark.

\subsection{Ablation Studies}

 \subsubsection{Varying the SSIM Threshold $s^*$}
 Figure~\ref{fig:ssim_tradeoff} illustrates the robustness–quality trade-off for various watermarking methods under four strong attacks, as the SSIM threshold \(s^*\) varies from 0.80 to 0.98. \emph{NullGuard} consistently outperforms all baselines by maintaining high WDR across all attack scenarios, especially under compression and geometric distortions, while other methods like StegaStamp and DwtDct degrade significantly as SSIM increases.

 \subsubsection{Varying the Detection Threshold $p^*$}
 
\begin{wraptable}{r}{0.52\textwidth}
\centering
\vspace{-0.25cm}
\footnotesize
\setlength{\tabcolsep}{4.0pt}
\renewcommand{\arraystretch}{1.05}
\caption{Influence of the decision threshold (\(p^{\!*}\)) on our detection performance. \(p^{\!*} = 0.9\) is used in our default settings.}
\vspace{0.3cm}
\begin{tabular}{lccccc}
\hline
\multirow{2}{*}{\textbf{\(p^{\!*}\)}} & 
\multirow{2}{*}{\textbf{FPR\,\(\downarrow\)}} &
\multicolumn{4}{c}{\textbf{WDR\,\(\uparrow\) before / after attack}}\\
\cline{3-6}
 &  &
\textbf{Clean} & \textbf{Rotation} & \textbf{Zhao23} &
\textbf{All w/o $\circlearrowright$}\\
\hline
\rowcolor{green!20}
0.90 & 0.060 & \textbf{0.999} & \textbf{0.740} & \textbf{0.990} & \textbf{0.732}\\
0.95 & 0.028 & 0.998 & 0.604 & 0.989 & 0.590\\
0.99 & \textbf{0.005} & 0.994 & 0.320 & 0.955 & 0.301\\
\hline
\end{tabular}
\label{tab:threshold_effect}
\vspace{-0.25cm}
\end{wraptable}
Table~\ref{tab:threshold_effect} analyzes the effect of varying the detection threshold \(p^*\) on \emph{NullGuard}’s watermark detection performance. Lowering \(p^*\) increases robustness under attacks like Rotation and Zhao23, but comes at the cost of higher false positive rates (FPR), highlighting a trade-off between sensitivity and precision. \emph{NullGuard} does not remove the trade-off but improves the operating point via semantically low-sensitivity embedding and structured preservation.

\subsubsection{Varying the Backbone Models}
\begin{figure}[t]
    \centering
    \includegraphics[width=.65\textwidth,keepaspectratio]{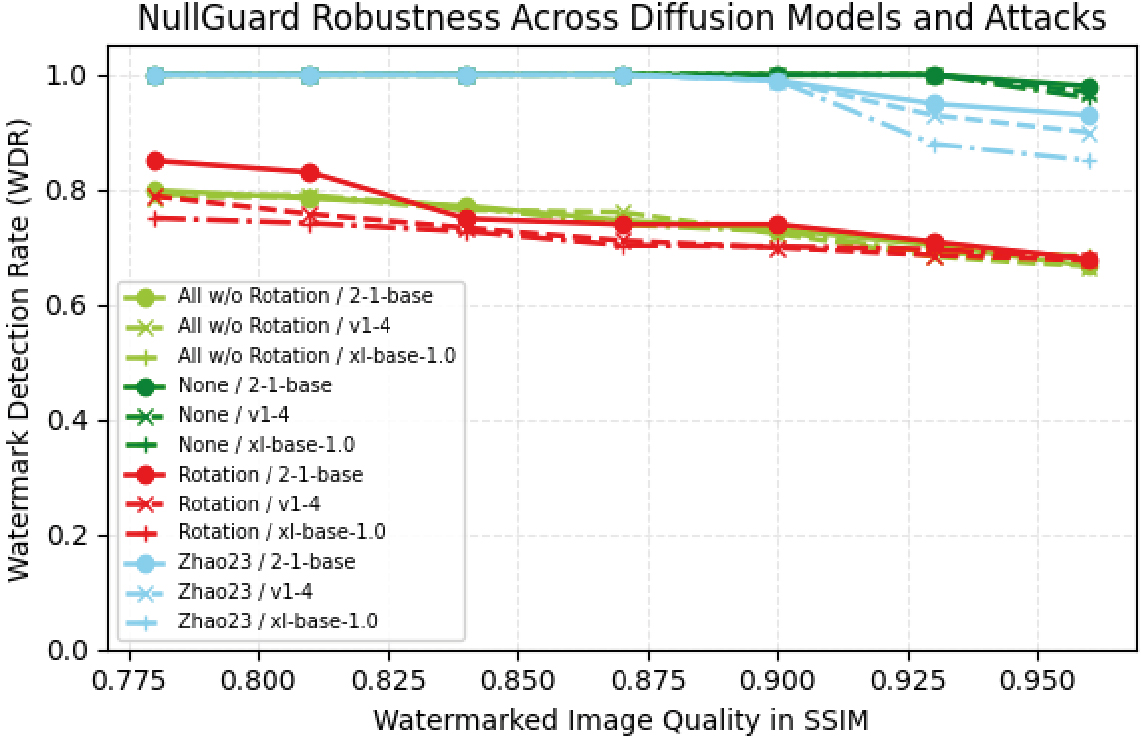}
    \vspace{0.3cm}
\caption{Robustness of our \emph{NullGuard} across different pre-trained Stable Diffusion backbones and attack settings. The plot reports WDR as a function of watermarked image quality measured by SSIM. Our \emph{NullGuard} maintains high detection rates across the 2-1-base, v1-4, and xl-base-1.0 backbones, with the strongest performance under no attack and consistent robustness under rotation, Zhao23 regeneration, and combined non-rotation attacks.}
    \label{fig:backbone}
    \vspace{-0.25cm}
\end{figure}

Figure~\ref{fig:backbone} shows that \emph{NullGuard} maintains strong WDR across three diffusion backbones (2-1-base, v1-4, xl-base-1.0) under varying SSIM thresholds and four attack conditions. While WDR slightly declines under severe attacks like Zhao23 and Rotation, \emph{NullGuard} remains consistently robust across all models, with 2-1-base showing the highest resilience.

Table~\ref{tab:attack_strength} compares the robustness of \emph{NullGuard}, ZoDiac, and StegaStamp under varying brightness and contrast distortions from 0.2 to 1.0. While all methods achieve perfect WDR in the no-attack setting, \emph{NullGuard} uniquely maintains a WDR of 1.000 across all attack strengths. ZoDiac is slightly less stable under lower thresholds, and StegaStamp shows notable drops in WDR (as low as 0.730) under strong contrast.
 Overall, our extensive experimental results indicate that the favorable imperceptibility–robustness balance arises from matched subspace embedding, LRS masking, lock-in refinement, and calibrated statistical verification, rather than bypassing the fundamental trade-off.

 Additional hyper-parameter studies covering the null-space embedding dimension, multi-band weight allocation, GNP refinement, and other ablations are given in the \emph{\textbf{Supplementary Material}}.



\section{Conclusion}

We presented \emph{NullGuard}, a training-free watermarking framework for embedding user-specific invisible signals in the null-space of a pretrained diffusion model. By combining key-derived orthogonal rotation, multi-band latent carrier shaping, LRS-guided support selection, LPIPS-bounded payload scaling, and lightweight scalar stabilization, \emph{NullGuard} preserves visual fidelity while maintaining robust detection. A calibrated keyed forward likelihood-gap verifier enables efficient watermark verification without model fine-tuning. Experiments on MS-COCO and DiffusionDB show that \emph{NullGuard} achieves strong robustness under diverse attacks while preserving higher image quality than existing baselines.

\section{Acknowledgement}
This work was partly supported by Institute for Information \& Communication Technology Planning \& Evaluation (IITP) grants funded by the Korean government (MSIT): (RS-2019-II190421, RS-2022-II220688, RS-2024-00437849, RS-2024-00337703, RS-2024-00436936,  RS-2023-00230337), and by the National Research Foundation of Korea (NRF) grant funded by the Korea government (MSIT) (No. RS-2023-00213456 and RS-2024-00356293). Also, this work was supported by the Cyber Investigation Support Technology Development Program (No.RS-2025-02304983) of the Korea Institute of Police Technology (KIPoT), funded by the Korean National Police Agency. Lastly, this work was supported by the InnoCORE program of the Ministry of Science and ICT (UNIST 1.260006.01)
\FloatBarrier


\bibliography{03_ref}
\end{document}